\documentclass[10pt,twocolumn,letterpaper]{article}

\usepackage[T1]{fontenc}
\usepackage[utf8]{inputenc}
\usepackage{mathptmx}
\usepackage[margin=0.75in,columnsep=0.25in]{geometry}
\usepackage{amsmath,amssymb}
\usepackage{graphicx}
\usepackage{booktabs}
\usepackage{multirow}
\usepackage[numbers,sort&compress]{natbib}
\usepackage{xcolor}
\usepackage{tikz}
\usetikzlibrary{positioning,arrows.meta,fit,calc}
\usepackage[font=small,labelfont=bf,skip=4pt]{caption}
\usepackage{enumitem}
\usepackage{microtype}
\usepackage[colorlinks=true,linkcolor=blue!50!black,citecolor=blue!50!black,urlcolor=blue!50!black]{hyperref}
\usepackage[capitalise,nameinlink]{cleveref}
\hypersetup{pdftitle={Domain-Adapted Stable Diffusion for Mask-Guided Residential Landscape Inpainting: A Small-Data Case Study},pdfauthor={Moazzam Umer Gondal, Muhammad Arham, Abdullah Umar, Hamad Ul Qudous}}

\setlist{nosep,leftmargin=*}
\newcommand{\dE}{\Delta E^{*}_{ab}}

\title{\Large\bfseries Domain-Adapted Stable Diffusion for Mask-Guided Residential\\ Landscape Inpainting: A Small-Data Case Study}

\author{
Moazzam Umer Gondal \qquad Muhammad Arham \qquad Abdullah Umar \qquad Hamad Ul Qudous\\[3pt]
{\normalsize National University of Computer and Emerging Sciences (FAST-NUCES), Lahore, Pakistan}\\
{\normalsize\texttt{moazzamumar22@gmail.com}}
}
\date{}

\begin{document}
\maketitle

\begin{abstract}
Text-guided diffusion models can generate convincing outdoor scenes, but redesigning the garden in a photograph of a real home requires two things that general-purpose models do not provide by default: familiarity with landscaping vocabulary (decking, stone pathways, hedging, raised planters) and strict preservation of everything outside the region being redesigned. We study a simple recipe that targets both. We briefly fine-tune the U-Net of Stable Diffusion~2 on 433 captioned landscaping images, keeping the autoencoder and text encoder frozen, and use the resulting checkpoint for mask-guided latent editing in which only a user-painted ground region is regenerated. We analyse 46 edits of 10 residential photographs produced in 11 exploratory sessions with recorded seeds and sampler settings. Because no ground-truth redesigns exist, we use reference-free measurements: the pipeline leaves pixels outside the estimated edit region unchanged (median PSNR 56.3\,dB, mean SSIM 0.998); the edit boundary carries no more edge energy than the original photograph (seam ratio 0.94 vs.\ 0.96); different seeds give visibly different layouts; and the magnitude of change is consistent with the denoising strength, as expected from SDEdit-style editing. We also show observed failure cases, including an ignored negation and an overly literal rendering of a prompt phrase.
\end{abstract}

\section{Introduction}
\label{sec:intro}

Homeowners, landscape designers and real-estate marketers often want to see what a specific yard would look like with a different design: a deck instead of patchy lawn, a stone path with planted borders, or a modern layout with raised planters. Producing such visualisations by hand is slow, and generic image editors offer little help with generating plausible new hardscape and planting that matches the perspective and lighting of the photograph.

Latent diffusion models~\cite{rombach2022ldm} conditioned on text~\cite{radford2021clip,ho2021cfg} have made photorealistic synthesis widely accessible, and the same models can edit existing images by partially noising them and denoising under a new prompt~\cite{meng2022sdedit}, optionally restricted to a mask~\cite{avrahami2022blended,avrahami2023bld,lugmayr2022repaint}. Two gaps remain for the landscaping use case. First, general text-to-image training data is not organised around landscaping terminology, so prompts such as \emph{``raised planters with trimmed hedges''} may not map reliably to the intended structures. Second, the house, fence, trees and sky in the photograph must remain unchanged; the edit should be confined to the ground region the user selects.

This report studies a deliberately simple and inexpensive recipe that addresses both gaps: (i) a short, full fine-tune of the Stable Diffusion~2 denoiser on a small set of captioned landscaping photographs, and (ii) mask-guided latent editing with the adapted model, using detailed style prompts and a negative prompt. Our contributions are:
\begin{itemize}
  \item a documented small-data adaptation of Stable Diffusion~2 to residential landscaping (433 images, effective batch size 4, single GPU), with the training configuration;
  \item a mask-guided editing protocol for redesigning only the ground region of a photograph, and the style prompt templates used in the deployed system;
  \item an exploratory evaluation of 46 edits over 10 photographs using reference-free measurements of edit locality, boundary seams and the effect of denoising strength;
  \item a qualitative analysis of observed failure cases, which we relate to known limitations of text encoders.
\end{itemize}
We discuss the scope and limitations of this study in \cref{sec:limitations}.

\section{Related Work}
\label{sec:related}

\paragraph{Diffusion and latent diffusion models.}
Denoising diffusion models learn to reverse a gradual noising process~\cite{ho2020ddpm}. Deterministic samplers such as DDIM~\cite{song2021ddim} and higher-order solvers such as DPM-Solver++~\cite{lu2022dpmsolverpp} reduce the number of network evaluations, and \citet{karras2022edm} organise the design space of samplers and noise schedules. Classifier-free guidance~\cite{ho2021cfg} became the standard way to trade diversity for prompt adherence. Latent diffusion models (LDMs)~\cite{rombach2022ldm} run the diffusion process in the latent space of a pretrained autoencoder, which made high-resolution text-to-image generation practical and underlies the Stable Diffusion family~\cite{stabilityai2022sd2}. More recently, flow matching~\cite{lipman2023flow} trains continuous-time models to follow straight probability paths, and rectified-flow transformers built on this idea have reached state-of-the-art text-to-image quality~\cite{esser2024sd3}. Our work uses a standard diffusion LDM; the same masked-editing idea could in principle be applied to flow-based backbones, which we have not tested.

\paragraph{Text-guided local editing and inpainting.}
SDEdit~\cite{meng2022sdedit} edits an image by adding noise up to an intermediate time and denoising under new guidance; the starting time controls a trade-off between faithfulness to the input and realism of the result. Blended Diffusion~\cite{avrahami2022blended} restricts CLIP-guided edits to a mask by blending the noised background into each step, and Blended Latent Diffusion~\cite{avrahami2023bld} transfers this idea to LDMs. RePaint~\cite{lugmayr2022repaint} performs inpainting with an unconditional diffusion model through resampling. Other approaches edit through the prompt rather than a mask: Prompt-to-Prompt~\cite{hertz2023p2p} manipulates cross-attention maps, InstructPix2Pix~\cite{brooks2023ip2p} follows natural-language edit instructions, and ControlNet~\cite{zhang2023controlnet} adds spatial conditions such as edges or depth. Our pipeline combines SDEdit-style partial noising with latent mask blending in the spirit of~\cite{avrahami2023bld}.

\paragraph{Adapting pretrained diffusion models.}
DreamBooth~\cite{ruiz2023dreambooth} fine-tunes a text-to-image model on a handful of images of a subject. Parameter-efficient methods reduce the cost of adaptation: LoRA~\cite{hu2022lora} learns low-rank weight updates, and DiffFit~\cite{xie2023difffit} fine-tunes only bias terms and newly added scaling factors, reporting performance competitive with full fine-tuning across downstream datasets. We instead perform a short \emph{full} fine-tune of the U-Net, which is simple to run with standard tooling~\cite{vonplaten2022diffusers}; comparing it against parameter-efficient alternatives is left to future work.

\section{Method}
\label{sec:method}

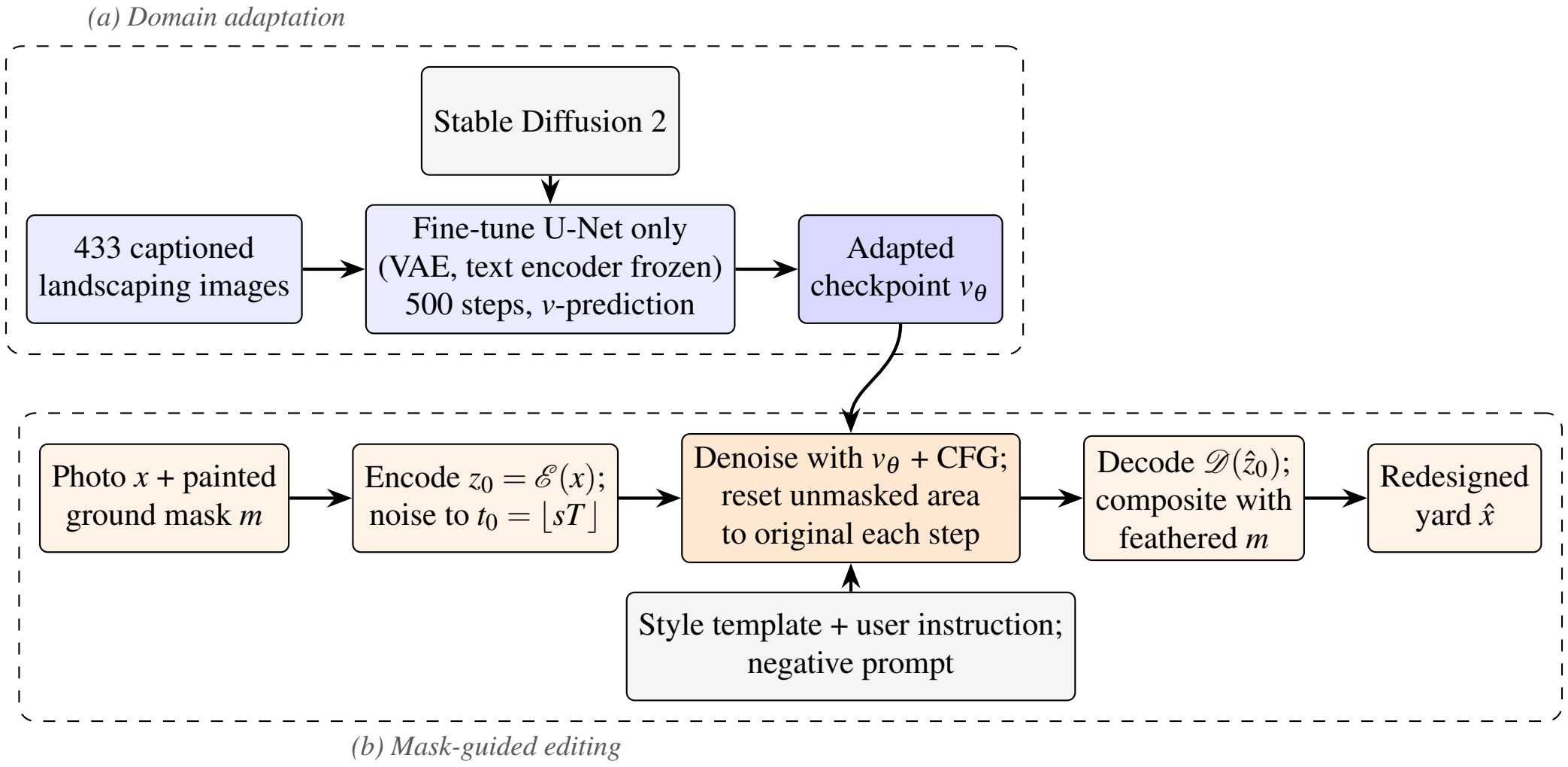
\begin{figure*}[t]
\centering
\begin{tikzpicture}[
  font=\footnotesize,
  box/.style={draw, rounded corners=2pt, align=center, minimum height=0.95cm, inner sep=3pt, fill=#1},
  box/.default={gray!8},
  arr/.style={-{Stealth[length=2.2mm]}, thick},
  lab/.style={font=\scriptsize\itshape, text=black!65}
]
\node[box=blue!8] (data) {433 captioned\\landscaping images};
\node[box=blue!8, right=0.55cm of data] (ft) {Fine-tune U-Net only\\(VAE, text encoder frozen)\\500 steps, $v$-prediction};
\node[box=blue!15, right=0.55cm of ft] (ckpt) {Adapted\\checkpoint $v_\theta$};
\node[box=gray!8, above=0.25cm of ft] (base) {Stable Diffusion 2};
\draw[arr] (data) -- (ft);
\draw[arr] (base) -- (ft);
\draw[arr] (ft) -- (ckpt);
\node[draw, dashed, rounded corners, inner sep=5pt, fit=(data)(ft)(ckpt)(base), label={[lab]above left:{(a) Domain adaptation}}] {};

\node[box=orange!10, below=1.05cm of data] (inp) {Photo $x$ + painted\\ground mask $m$};
\node[box=orange!10, right=0.55cm of inp] (enc) {Encode $z_0=\mathcal{E}(x)$;\\noise to $t_0=\lfloor sT\rfloor$};
\node[box=orange!18, right=0.55cm of enc] (den) {Denoise with $v_\theta$ + CFG;\\reset unmasked area\\to original each step};
\node[box=orange!10, right=0.55cm of den] (dec) {Decode $\mathcal{D}(\hat z_0)$;\\composite with\\feathered $m$};
\node[box=orange!10, right=0.55cm of dec] (out) {Redesigned\\yard $\hat x$};
\node[box=gray!8, below=0.25cm of den] (txt) {Style template + user instruction;\\negative prompt};
\draw[arr] (inp) -- (enc);
\draw[arr] (enc) -- (den);
\draw[arr] (den) -- (dec);
\draw[arr] (dec) -- (out);
\draw[arr] (txt) -- (den);
\draw[arr] (ckpt.south) to[out=-90,in=90] (den.north);
\node[draw, dashed, rounded corners, inner sep=5pt, fit=(inp)(enc)(den)(dec)(out)(txt), label={[lab]below left:{(b) Mask-guided editing}}] {};
\end{tikzpicture}
\caption{Overview. (a) The Stable Diffusion~2 denoiser is briefly fine-tuned on captioned landscaping photographs. (b) At edit time only the masked ground region is regenerated: the image is encoded, partially noised according to the denoising strength $s$, and denoised with the adapted model while the unmasked area is reset to the original latent at every step; the decoded result is composited with the input using a feathered mask.}
\label{fig:overview}
\end{figure*}

\Cref{fig:overview} summarises the approach. We first review the latent diffusion model, then describe the adaptation (\cref{sec:adapt}) and the editing procedure (\cref{sec:edit}).

\subsection{Background: latent diffusion}
An LDM~\cite{rombach2022ldm} consists of an autoencoder $(\mathcal{E},\mathcal{D})$, a text encoder $\tau$, and a denoising U-Net. An image $x$ is mapped to a latent $z_0=\mathcal{E}(x)$ (for a $512\times512$ image, $z_0\in\mathbb{R}^{4\times64\times64}$). The forward process produces noisy latents
\begin{equation}
z_t=\sqrt{\bar\alpha_t}\,z_0+\sqrt{1-\bar\alpha_t}\,\epsilon,\qquad \epsilon\sim\mathcal{N}(0,I),
\end{equation}
for $t\in\{1,\dots,T\}$ with a decreasing schedule $\bar\alpha_t$~\cite{ho2020ddpm}. The $768\times768$ Stable Diffusion~2 checkpoint used here is trained with the $v$-parameterisation~\cite{salimans2022progressive}: the network $v_\theta(z_t,t,\tau(c))$ predicts $v_t=\sqrt{\bar\alpha_t}\,\epsilon-\sqrt{1-\bar\alpha_t}\,z_0$ for a caption $c$, trained with
\begin{equation}
\mathcal{L}(\theta)=\mathbb{E}_{z_0,c,\epsilon,t}\big\|v_t-v_\theta\big(z_t,t,\tau(c)\big)\big\|_2^2 .
\label{eq:loss}
\end{equation}
At sampling time, classifier-free guidance~\cite{ho2021cfg} combines conditional and unconditional predictions,
\begin{equation}
\tilde v=v_\theta(z_t,t,\varnothing)+w\big(v_\theta(z_t,t,c)-v_\theta(z_t,t,\varnothing)\big),
\label{eq:cfg}
\end{equation}
where $w$ is the guidance (CFG) scale and $\varnothing$ denotes the empty prompt (or a negative prompt, when one is supplied). Guidance is applied in the same way to $\epsilon$- and $v$-predictions.

\subsection{Domain adaptation on landscaping images}
\label{sec:adapt}
\paragraph{Data.} The team collected 433 photographs of residential gardens and landscaping and wrote one plain-language caption per image describing the visible landscaping elements, for example \emph{``Suburban stone pathway. Lush green plants on sides. Variety of leaf shapes. Well-trimmed hedge on fence. Gravel border along path. Pergola with seating area.''} Images are stored in an image-folder format with a JSON-lines caption file.

\paragraph{Training.} Starting from the public Stable Diffusion~2 weights~\cite{stabilityai2022sd2}, we fine-tune only the U-Net with the objective of \cref{eq:loss}, keeping $\mathcal{E}$, $\mathcal{D}$ and $\tau$ frozen, using the Diffusers text-to-image training script~\cite{vonplaten2022diffusers}. \Cref{tab:train} lists the configuration. Images are resized and centre-cropped to $512\times512$ with random horizontal flips; note that the base model's native resolution is $768\times768$. We use AdamW at a constant learning rate of $10^{-5}$, FP16 mixed precision, gradient checkpointing, and an exponential moving average (EMA) of the weights. With 433 images and an effective batch of 4, the 500-step configuration corresponds to roughly 4.6 passes over the data. The outputs analysed in \cref{sec:setup} were generated with a checkpoint from this fine-tuning effort, recorded as \texttt{250e\_v4} in their generation metadata. The intent of this short schedule is to strengthen the association between landscaping vocabulary and the corresponding visual structures without overwriting the base model's general knowledge.

\begin{table}[t]
\centering
\small
\caption{Fine-tuning configuration.}
\label{tab:train}
\begin{tabular}{@{}ll@{}}
\toprule
Base model & Stable Diffusion 2 ($v$-prediction) \\
Trainable part & U-Net (VAE, text encoder frozen) \\
Training images & 433, one caption each \\
Resolution & $512\times512$, centre crop, random flip \\
Optimisation steps & 500 \\
Batch & 1 per device $\times$ 4 accumulation (single GPU) \\
Optimiser & AdamW, $\beta=(0.9,0.999)$, wd $10^{-2}$ \\
Learning rate & $10^{-5}$, constant, no warm-up \\
Gradient clipping & max norm 1.0 \\
Precision / memory & FP16, gradient checkpointing \\
EMA & enabled \\
Checkpoints & every 50 steps \\
\bottomrule
\end{tabular}
\end{table}

\subsection{Mask-guided editing}
\label{sec:edit}
Given a photograph $x$, a binary mask $m$ painted by the user over the ground region, a prompt $c$ and a denoising strength $s\in(0,1]$, we proceed as follows (\cref{fig:overview}b).
\begin{enumerate}
  \item \textbf{Initialisation.} The image and mask are resized to $512\times512$, the image is encoded to $z_0=\mathcal{E}(x)$, and a latent-resolution mask $\tilde m$ is obtained by downsampling $m$. Following SDEdit~\cite{meng2022sdedit}, the latent is noised to time $t_0=\lfloor sT\rfloor$, so that larger $s$ discards more of the original content inside the mask. In the deployed system the masked region is initialised from the original content rather than from pure noise.
  \item \textbf{Masked denoising.} The adapted model denoises from $t_0$ to $0$ using \cref{eq:cfg}. At every step, the model's estimate of the clean latent, $\hat z_0^{(t)}$, is kept only inside the mask and replaced by the original latent outside it,
  \begin{equation}
  \hat z_0^{(t)}\leftarrow\tilde m\odot\hat z_0^{(t)}+(1-\tilde m)\odot z_0 ,
  \label{eq:blend}
  \end{equation}
  before the sampler takes its next step. This is similar in spirit to Blended Latent Diffusion~\cite{avrahami2023bld}, which blends noisy latents instead.
  \item \textbf{Compositing.} The final latent $\hat z_0$ is decoded, and the result is composited with the input in pixel space using a mask feathered with a 4-pixel blur, so that pixels outside the mask are copied from the input.
\end{enumerate}
We ran this procedure through the image-to-image inpainting interface of the Stable Diffusion Web UI~\cite{automatic1111webui}.

\paragraph{Prompts.} The prompt sent to the model concatenates a \emph{style template} with an optional free-text user instruction. We wrote seven templates (Native Australian, Coastal, Tropical, Cottage, Formal, Modern Australian and Desert gardens), each describing characteristic plant species, hardscape elements and composition, and ending with photographic quality descriptors. A fixed negative prompt lists elements to exclude, such as people, animals, vehicles, additional buildings, water bodies and urban elements, so that the model concentrates on landscaping. These templates and this negative prompt belong to the deployed system; the outputs analysed in \cref{sec:setup,sec:results} were produced with short free-text prompts instead. In the final system the guidance scale $w$ is exposed to the user as an ``AI creativity'' control, the sampler is Euler with 120 steps and $s=0.8$, and the $512\times512$ result is enlarged $2\times$ with Lanczos resampling followed by light smoothing and sharpening. We also prepared an upscaling pass that enlarges the image $2\times$ with Real-ESRGAN~\cite{wang2021realesrgan} followed by low-strength image-to-image refinement, but it was not used in the final system.

\section{Experimental Setup}
\label{sec:setup}

\paragraph{Edit sessions.} We analyse the outputs of 11 exploratory editing sessions conducted with the adapted checkpoint (identifier \texttt{250e\_v4} in the generation metadata). Each session takes one residential photograph, mostly bare lawns or unfinished dirt yards in front of houses and fences, and produces four or five $512\times512$ redesigns of the ground region. Sessions S2 and S3 use the same photograph with different settings, giving 10 distinct photographs and 46 outputs in total. Generation parameters were recorded by the Web UI in the output files: the sampler (DPM++~2M with the Karras noise schedule~\cite{lu2022dpmsolverpp,karras2022edm} in S1--S5, Euler~\cite{karras2022edm} in S6--S11), CFG scale (8--24), denoising strength (0.80--0.95), number of steps (60 or 120), seed (for the three $2\times2$ grids in S1--S3, only the first seed is recorded), and prompt. Prompts in these sessions are short instructions such as \emph{``stone pathway, flowers''}, \emph{``logical modern landscaping, wooden deck''} or \emph{``simple modern landscaping, wooden deck, small swimming pool with stone edges at the back''}, Negative prompts varied: 27 outputs used one of six generic quality-related negative prompts adapted from online templates, and 19 outputs used none. Settings were varied as the sessions progressed rather than according to a factorial design, so the sessions should be read as an exploratory study rather than a controlled ablation.

\paragraph{Estimating the edit region.} The masks were not stored with the outputs, so we estimate the edited region $R$ of each session from the outputs themselves. Inputs are resized to $512\times512$ with Lanczos resampling, which aligns them with the outputs. For each output we compute the per-pixel CIELAB colour difference $\dE$ (CIE76) to the input, smooth it with a Gaussian ($\sigma=3$\,px), and mark pixels with $\dE>12$. A pixel belongs to $R$ if it is marked in at least half of the session's outputs; we then apply morphological closing and opening with a 15-pixel elliptical element and keep connected components larger than 1\% of the image. The resulting regions cover the lower ground area of each photograph (40--52\% of the image, mean 46.5\%) and are insensitive to the threshold: before morphological clean-up, the mean majority-vote area is 47.1\%, 46.3\% and 45.3\% for thresholds 8, 12 and 16.

\paragraph{Measurements.} Since there are no reference redesigns, we use reference-free measurements:
\begin{itemize}
  \item \textbf{Preservation outside $R$}: PSNR and SSIM~\cite{wang2004ssim} (on greyscale images, default $7\times7$ window) between input and output on the complement of $R$, excluding a 12-pixel band around its boundary. Since the Web UI copies original pixels back outside the mask, high values are expected; the measurement verifies that edits do not leak into the house, trees and sky.
  \item \textbf{Edit magnitude}: mean $\dE$ inside $R$.
  \item \textbf{Seam ratio}: mean Sobel gradient magnitude within 3\,px of the (estimated) boundary of $R$ divided by that in a ring 6--14\,px from the boundary (image borders excluded). A visible seam raises this ratio; we compare it with the same ratio computed on the unedited input.
\end{itemize}

\section{Results}
\label{sec:results}

\begin{table*}[t]
\centering
\small
\caption{Per-session settings and measurements. $n$: number of outputs. Area: estimated edit region (\% of image). PSNR and SSIM are computed outside the edit region (PSNR values above 60\,dB are clipped to 60 before averaging). $\dE$: mean colour change inside the region. Seam: boundary-to-ring gradient ratio for outputs / for the input. S2 and S3 share the same photograph.}
\label{tab:sessions}
\setlength{\tabcolsep}{5pt}
\begin{tabular}{@{}lrlllrrrrrc@{}}
\toprule
 & & \multicolumn{4}{c}{Generation settings} & & \multicolumn{2}{c}{Outside region} & Inside & \\
\cmidrule(lr){3-6}\cmidrule(lr){8-9}\cmidrule(lr){10-10}
Session & $n$ & Sampler & CFG & $s$ & Steps & Area & PSNR$\uparrow$ & SSIM$\uparrow$ & $\dE$ & Seam (out / in) \\
\midrule
S1 & 4 & DPM++ & 12 & 0.95 & 120 & 45 & 51.5 & 0.998 & 44.8 & 1.08 / 0.91 \\
S2 & 4 & DPM++ & 11 & 0.90 & 120 & 45 & 59.5 & 1.000 & 40.6 & 0.78 / 0.88 \\
S3 & 4 & DPM++ & 8 & 0.85 & 120 & 46 & $>$60 & 1.000 & 40.2 & 0.85 / 0.95 \\
S4 & 4 & DPM++ & 12 & 0.85 & 60 & 52 & $>$60 & 1.000 & 39.3 & 0.99 / 1.26 \\
S5 & 4 & DPM++ & 12--15 & 0.80--0.95 & 120 & 41 & 52.1 & 0.998 & 35.2 & 0.91 / 0.95 \\
S6 & 4 & Euler & 15 & 0.80 & 120 & 44 & $>$60 & 1.000 & 32.3 & 0.91 / 1.00 \\
S7 & 4 & Euler & 15 & 0.80 & 120 & 50 & 57.2 & 1.000 & 35.5 & 1.01 / 1.13 \\
S8 & 4 & Euler & 15--20.5 & 0.80 & 120 & 50 & 56.3 & 0.999 & 35.0 & 0.87 / 0.88 \\
S9 & 4 & Euler & 20.5 & 0.80 & 120 & 40 & 55.6 & 0.999 & 38.0 & 0.95 / 1.07 \\
S10 & 5 & Euler & 20.5 & 0.80 & 120 & 49 & 37.5 & 0.989 & 35.8 & 1.23 / 0.95 \\
S11 & 5 & Euler & 24 & 0.80 & 120 & 48 & 53.8 & 0.999 & 36.0 & 0.75 / 0.63 \\
\midrule
All & 46 &  &  &  &  & 46 & 56.3$^\dagger$ & 0.998 & 37.4 & 0.94 / 0.96 \\
\bottomrule
\multicolumn{11}{@{}l}{\footnotesize $^\dagger$Median over all 46 outputs (unclipped).}
\end{tabular}
\end{table*}

\begin{figure}[t]
\centering
\includegraphics[width=\linewidth]{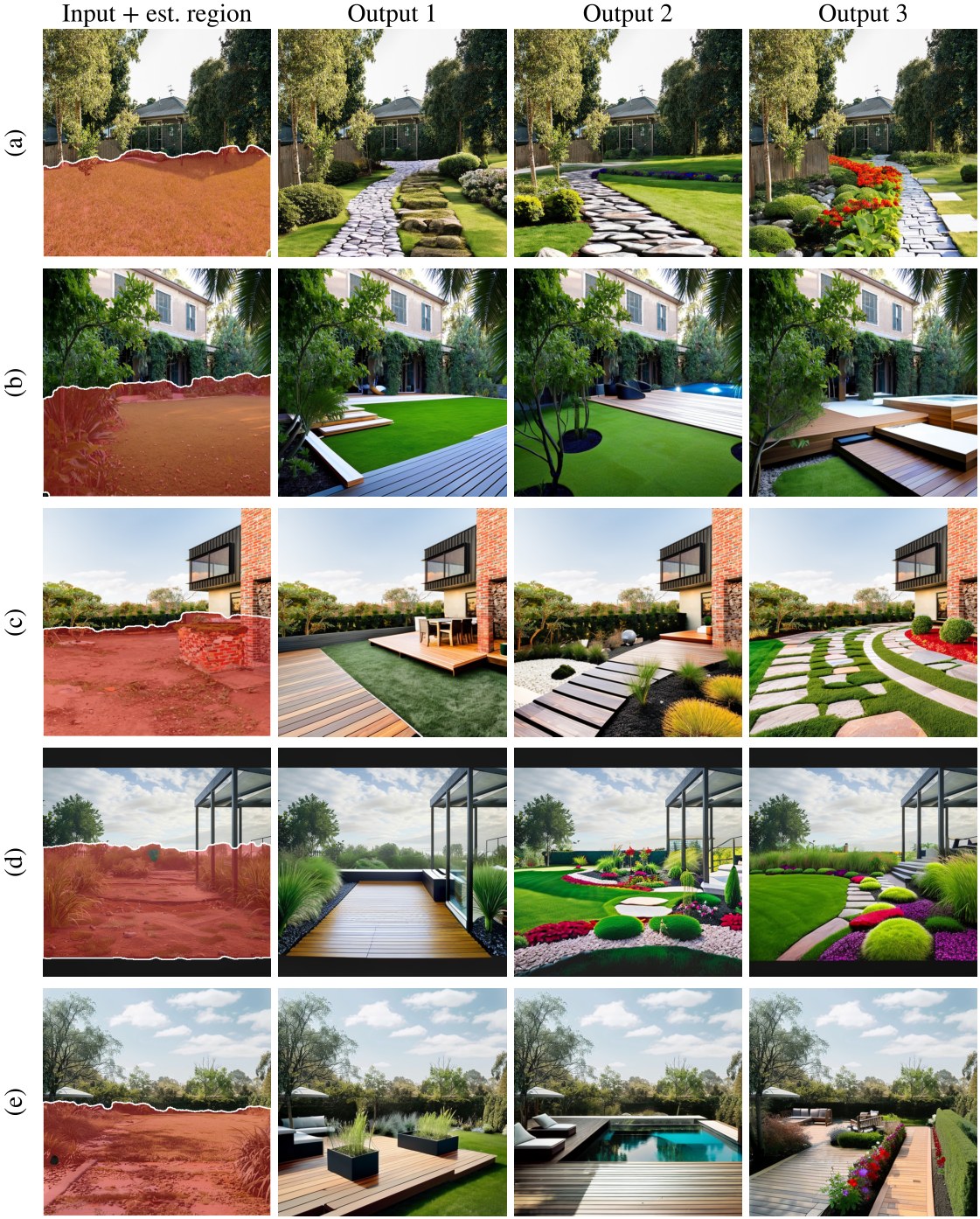}
\caption{Example edits. The first column shows the input with the estimated edit region in red. (a)~S2, \emph{``stone pathway, flowers''}, three seeds of the same prompt. (b)~S7, \emph{``logical modern landscaping, wooden deck''}, three seeds. (c)~S8, \emph{``\ldots wooden deck''}, \emph{``\ldots wooden deck, stone pathway''}, \emph{``stone pathway with small flower edges with trimmed grass''} (CFG 15 for the first two, 20.5 for the third). (d)~S10, \emph{``simple modern landscaping with a wooden deck''} and two outputs of \emph{``\ldots colorful flowers and a stone pathway. green trimmed grass''}. (e)~S11, \emph{``\ldots small raised planters, wooden deck''}, \emph{``\ldots wooden deck, small swimming pool with stone edges at the back''}, \emph{``wooden deck, stone pathway, trimmed hedges, flowers''}.}
\label{fig:qual}
\end{figure}

\Cref{tab:sessions} reports the measurements for each session, and \cref{fig:qual} shows representative outputs.

\paragraph{Edits stay inside the selected region.} Outside the estimated edit region, outputs are close to identical to the input: the median PSNR is 56.3\,dB, the mean SSIM is 0.998, and 44 of the 46 outputs exceed 40\,dB. The two lowest values (27.3 and 33.5\,dB) occur in S10, whose input has black letterbox borders; the changed pixels there lie in the lower border and in a thin strip directly above the estimated boundary. This reflects disagreement between outputs about how far the edit extends, not global leakage. Qualitatively (\cref{fig:qual}), houses, fences, trees, sky and existing structures such as the brick chimney in (c) are unchanged, while the entire ground region is redesigned.

\paragraph{No visible seams at the boundary.} Averaged over sessions, the seam ratio of the outputs (0.94) is slightly below that of the unedited inputs (0.96), and in 8 of the 11 sessions the output ratio is not higher than the input ratio. The latent blending at every step lets the model align new content with the surrounding context, and the feathered composite hides the remaining discontinuity. S1, S10 and S11 are exceptions where new edges, such as path borders and the base of planting beds, coincide with the boundary.

\paragraph{Different seeds give different designs.} With an identical prompt and settings, different seeds produce different layouts: in \cref{fig:qual}a, the same instruction yields a central path flanked by shrubs, a diagonal path with a planted border, and a path beside a dense flower bed. \Cref{fig:qual}b shows the same for a deck prompt. For a design-exploration tool this diversity is desirable, since a user can generate several alternatives for the same yard. We do not report a numerical diversity score: pixel-level measures such as in-region SSIM are already low between any output and the original bare yard, so they do not separate layout changes from texture changes.

\begin{figure}[t]
\centering
\includegraphics[width=\linewidth]{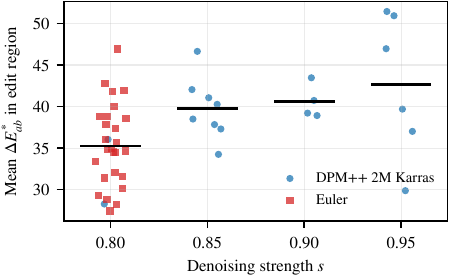}
\caption{Mean colour change inside the edit region versus denoising strength $s$ for all 46 outputs (horizontal jitter added). Black bars show the mean at each $s$.}
\label{fig:denoise}
\end{figure}

\paragraph{Denoising strength and the amount of change.} \Cref{fig:denoise} plots the in-region change against $s$. The mean $\dE$ increases with the denoising strength: 35.2 at $s=0.80$ (28 outputs), 39.7 at $0.85$, 40.6 at $0.90$ and 42.6 at $0.95$. This is consistent with the faithfulness--realism trade-off of SDEdit~\cite{meng2022sdedit}: starting from a noisier latent retains less of the original lawn or soil. Within S5, the only session that varies $s$ on a single photograph, the two outputs at $s=0.95$ also change more (37.0 and 39.7) than the two at $s=0.80$ (28.3 and 36.0), although these also differ in CFG scale and negative prompt. Because $s$ is also confounded with the photograph, prompt and sampler across sessions, we read this as a consistent trend rather than a measured effect.

\paragraph{Adherence to landscaping vocabulary.} Across sessions, the prompted elements are generally rendered and placed sensibly in the scene's perspective: wooden decks attach to the house, stone pathways run into the depth of the yard, raised planters and lounge furniture sit on the deck, and a requested pool appears at the back of the yard (\cref{fig:qual}e). Attributing this to the fine-tuning would require a base-model comparison (\cref{sec:limitations}).

\begin{figure*}[t]
\centering
\includegraphics[width=\linewidth]{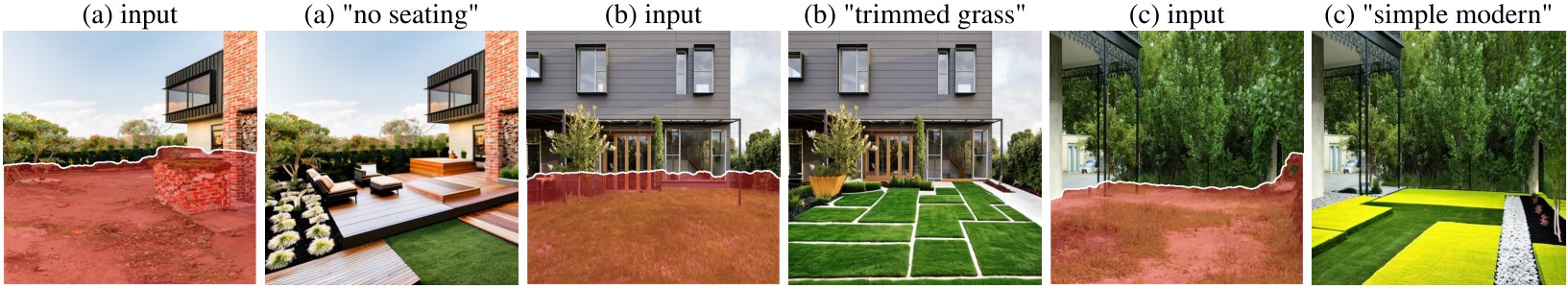}
\caption{Observed failure cases (one output each). (a)~\emph{``\ldots wooden deck with no seating, stone pathway clear of any flowers \ldots''}: lounge seating appears despite the negation. (b)~\emph{``flowers, logical modern landscaping, green trimmed grass''}: the lawn is cut into a grid by paved lines. (c)~\emph{``simple modern landscaping''} at CFG 20.5: an unnaturally saturated yellow-green ground cover.}
\label{fig:fail}
\end{figure*}

\paragraph{Failure cases.} \Cref{fig:fail} shows three observed failures. (a)~\emph{Negation is ignored}: asking for a deck ``with no seating'' produces lounge furniture on the deck. (Flowers also appear, but the same prompt asks for flower planters, so that part is ambiguous.) This agrees with evidence that CLIP-style text encoders do not reliably understand negation~\cite{alhamoud2025negation}; negated concepts belong in the negative prompt instead. (b)~\emph{Unintended interpretation}: the lawn is cut into rectangles by white paving lines, possibly a literal reading of ``trimmed'' or of ``logical modern landscaping''; other outputs with ``green trimmed grass'' show ordinary lawns (e.g.\ \cref{fig:qual}d). (c)~\emph{Implausible colour}: a minimal prompt at a high guidance scale yields a saturated yellow-green surface. We hypothesise that this is related to the large guidance scale, but our data do not isolate the cause. We also observed that the model sometimes adds elements that were not requested, such as a pool and a hot tub for the prompt ``logical modern landscaping, wooden deck'' (\cref{fig:qual}b), which may reflect the composition of the training images.

\section{Limitations}
\label{sec:limitations}

\begin{itemize}
  \item \textbf{No baseline comparison.} We did not compare the adapted checkpoint with the unadapted Stable Diffusion~2 model, a dedicated inpainting model, or other editing methods under identical masks, prompts and seeds. We therefore cannot quantify the benefit of fine-tuning; the measurements above characterise the full pipeline.
  \item \textbf{Small, exploratory sample.} The analysis covers 46 outputs of 10 photographs, and settings were changed between sessions rather than varied systematically.
  \item \textbf{Estimated masks and low-level metrics.} The edit regions are inferred from the outputs, which makes the preservation measurement partly self-consistent by construction. PSNR, SSIM, $\dE$ and gradient ratios do not measure realism, design quality or prompt alignment. Perceptual metrics such as LPIPS~\cite{zhang2018lpips}, text--image alignment metrics such as CLIPScore~\cite{hessel2021clipscore}, and a user study with landscape designers would give a more complete picture.
  \item \textbf{Training choices.} The fine-tune is short, uses a single caption per image, trains at $512\times512$ although the base model was trained at $768\times768$, and was not tuned or compared against parameter-efficient methods~\cite{hu2022lora,xie2023difffit}. The exact training step of the analysed checkpoint (\texttt{250e\_v4}) was not recorded, so we cannot confirm that it corresponds to the final step of the configuration in \cref{tab:train}. The training images and weights are not publicly released.
  \item \textbf{Deployed prompts not evaluated.} The style templates and the fixed negative prompt of the deployed system were not used in the analysed sessions. The negative prompt also ends with phrases that describe desired content (greenery, flowering plants, stone pathways), which as a negative prompt would push the model away from them, and two templates request water features or statues that the negative prompt excludes. These inconsistencies should be resolved and evaluated in future work.
  \item \textbf{Scope.} All photographs are of residential yards with the ground region masked; we do not test other scene types, very small masks, or edits that add tall structures above the horizon.
\end{itemize}

\section{Conclusion and Future Work}
\label{sec:conclusion}

We described a small-data adaptation of Stable Diffusion~2 to residential landscaping and its use for mask-guided redesign of the ground region in real photographs. In 46 edits of 10 photographs, the pipeline left content outside the selected region unchanged, produced no measurable seams at the edit boundary, generated visibly different layouts across seeds, and changed the masked content more at higher denoising strengths. The observed failures point to weaknesses in language grounding, such as an ignored negation and unintended interpretations of prompt phrases. The most important next step is a controlled comparison of the base and adapted models, and of full versus parameter-efficient fine-tuning, on a fixed set of photographs, masks, prompts and seeds, evaluated with prompt-alignment metrics and a user study. Further directions include spatial conditioning on depth or segmentation maps~\cite{zhang2023controlnet} to better respect scene geometry, and porting the editing protocol to newer flow-matching backbones~\cite{esser2024sd3}.

\section*{Acknowledgements}
This work was carried out as a Final Year Project in the BS Data Science programme at FAST-NUCES, Lahore (2024--2025). Code for the editing service, the training configuration and example results are available at \url{https://github.com/moazzamumer/Landscape-Art-Studio}.

{\small
\bibliographystyle{plainnat}
\bibliography{refs}

\begin{thebibliography}{28}
\providecommand{\natexlab}[1]{#1}
\providecommand{\url}[1]{\texttt{#1}}
\expandafter\ifx\csname urlstyle\endcsname\relax
  \providecommand{\doi}[1]{doi: #1}\else
  \providecommand{\doi}{doi: \begingroup \urlstyle{rm}\Url}\fi

\bibitem[Alhamoud et~al.(2025)Alhamoud, Alshammari, Tian, Li, Torr, Kim, and
  Ghassemi]{alhamoud2025negation}
Kumail Alhamoud, Shaden Alshammari, Yonglong Tian, Guohao Li, Philip H.~S.
  Torr, Yoon Kim, and Marzyeh Ghassemi.
\newblock Vision-language models do not understand negation.
\newblock In \emph{IEEE/CVF Conference on Computer Vision and Pattern
  Recognition (CVPR)}, pages 29612--29622, 2025.

\bibitem[{AUTOMATIC1111}(2022)]{automatic1111webui}
{AUTOMATIC1111}.
\newblock {Stable Diffusion Web UI}.
\newblock \url{https://github.com/AUTOMATIC1111/stable-diffusion-webui}, 2022.

\bibitem[Avrahami et~al.(2022)Avrahami, Lischinski, and
  Fried]{avrahami2022blended}
Omri Avrahami, Dani Lischinski, and Ohad Fried.
\newblock Blended diffusion for text-driven editing of natural images.
\newblock In \emph{IEEE/CVF Conference on Computer Vision and Pattern
  Recognition (CVPR)}, pages 18208--18218, 2022.

\bibitem[Avrahami et~al.(2023)Avrahami, Fried, and Lischinski]{avrahami2023bld}
Omri Avrahami, Ohad Fried, and Dani Lischinski.
\newblock Blended latent diffusion.
\newblock \emph{ACM Transactions on Graphics (Proc. SIGGRAPH)}, 42\penalty0
  (4), 2023.

\bibitem[Brooks et~al.(2023)Brooks, Holynski, and Efros]{brooks2023ip2p}
Tim Brooks, Aleksander Holynski, and Alexei~A. Efros.
\newblock {InstructPix2Pix}: Learning to follow image editing instructions.
\newblock In \emph{IEEE/CVF Conference on Computer Vision and Pattern
  Recognition (CVPR)}, pages 18392--18402, 2023.

\bibitem[Esser et~al.(2024)Esser, Kulal, Blattmann, Entezari, M{\"u}ller,
  Saini, Levi, Lorenz, Sauer, Boesel, Podell, Dockhorn, English, Lacey,
  Goodwin, Marek, and Rombach]{esser2024sd3}
Patrick Esser, Sumith Kulal, Andreas Blattmann, Rahim Entezari, Jonas
  M{\"u}ller, Harry Saini, Yam Levi, Dominik Lorenz, Axel Sauer, Frederic
  Boesel, Dustin Podell, Tim Dockhorn, Zion English, Kyle Lacey, Alex Goodwin,
  Yannik Marek, and Robin Rombach.
\newblock Scaling rectified flow transformers for high-resolution image
  synthesis.
\newblock In \emph{International Conference on Machine Learning (ICML)}, 2024.

\bibitem[Hertz et~al.(2023)Hertz, Mokady, Tenenbaum, Aberman, Pritch, and
  Cohen-Or]{hertz2023p2p}
Amir Hertz, Ron Mokady, Jay Tenenbaum, Kfir Aberman, Yael Pritch, and Daniel
  Cohen-Or.
\newblock Prompt-to-prompt image editing with cross-attention control.
\newblock In \emph{International Conference on Learning Representations
  (ICLR)}, 2023.

\bibitem[Hessel et~al.(2021)Hessel, Holtzman, Forbes, Le~Bras, and
  Choi]{hessel2021clipscore}
Jack Hessel, Ari Holtzman, Maxwell Forbes, Ronan Le~Bras, and Yejin Choi.
\newblock {CLIPScore}: A reference-free evaluation metric for image captioning.
\newblock In \emph{Conference on Empirical Methods in Natural Language
  Processing (EMNLP)}, pages 7514--7528, 2021.

\bibitem[Ho and Salimans(2021)]{ho2021cfg}
Jonathan Ho and Tim Salimans.
\newblock Classifier-free diffusion guidance.
\newblock In \emph{NeurIPS 2021 Workshop on Deep Generative Models and
  Downstream Applications}, 2021.
\newblock arXiv:2207.12598.

\bibitem[Ho et~al.(2020)Ho, Jain, and Abbeel]{ho2020ddpm}
Jonathan Ho, Ajay Jain, and Pieter Abbeel.
\newblock Denoising diffusion probabilistic models.
\newblock In \emph{Advances in Neural Information Processing Systems
  (NeurIPS)}, volume~33, pages 6840--6851, 2020.

\bibitem[Hu et~al.(2022)Hu, Shen, Wallis, Allen-Zhu, Li, Wang, Wang, and
  Chen]{hu2022lora}
Edward~J. Hu, Yelong Shen, Phillip Wallis, Zeyuan Allen-Zhu, Yuanzhi Li, Shean
  Wang, Lu~Wang, and Weizhu Chen.
\newblock {LoRA}: Low-rank adaptation of large language models.
\newblock In \emph{International Conference on Learning Representations
  (ICLR)}, 2022.

\bibitem[Karras et~al.(2022)Karras, Aittala, Aila, and Laine]{karras2022edm}
Tero Karras, Miika Aittala, Timo Aila, and Samuli Laine.
\newblock Elucidating the design space of diffusion-based generative models.
\newblock In \emph{Advances in Neural Information Processing Systems
  (NeurIPS)}, 2022.

\bibitem[Lipman et~al.(2023)Lipman, Chen, Ben-Hamu, Nickel, and
  Le]{lipman2023flow}
Yaron Lipman, Ricky T.~Q. Chen, Heli Ben-Hamu, Maximilian Nickel, and Matt Le.
\newblock Flow matching for generative modeling.
\newblock In \emph{International Conference on Learning Representations
  (ICLR)}, 2023.

\bibitem[Lu et~al.(2025)Lu, Zhou, Bao, Chen, Li, and Zhu]{lu2022dpmsolverpp}
Cheng Lu, Yuhao Zhou, Fan Bao, Jianfei Chen, Chongxuan Li, and Jun Zhu.
\newblock {DPM-Solver++}: Fast solver for guided sampling of diffusion
  probabilistic models.
\newblock \emph{Machine Intelligence Research}, 22:\penalty0 730--751, 2025.
\newblock arXiv:2211.01095.

\bibitem[Lugmayr et~al.(2022)Lugmayr, Danelljan, Romero, Yu, Timofte, and
  Van~Gool]{lugmayr2022repaint}
Andreas Lugmayr, Martin Danelljan, Andres Romero, Fisher Yu, Radu Timofte, and
  Luc Van~Gool.
\newblock {RePaint}: Inpainting using denoising diffusion probabilistic models.
\newblock In \emph{IEEE/CVF Conference on Computer Vision and Pattern
  Recognition (CVPR)}, pages 11461--11471, 2022.

\bibitem[Meng et~al.(2022)Meng, He, Song, Song, Wu, Zhu, and
  Ermon]{meng2022sdedit}
Chenlin Meng, Yutong He, Yang Song, Jiaming Song, Jiajun Wu, Jun-Yan Zhu, and
  Stefano Ermon.
\newblock {SDEdit}: Guided image synthesis and editing with stochastic
  differential equations.
\newblock In \emph{International Conference on Learning Representations
  (ICLR)}, 2022.

\bibitem[Radford et~al.(2021)Radford, Kim, Hallacy, Ramesh, Goh, Agarwal,
  Sastry, Askell, Mishkin, Clark, Krueger, and Sutskever]{radford2021clip}
Alec Radford, Jong~Wook Kim, Chris Hallacy, Aditya Ramesh, Gabriel Goh,
  Sandhini Agarwal, Girish Sastry, Amanda Askell, Pamela Mishkin, Jack Clark,
  Gretchen Krueger, and Ilya Sutskever.
\newblock Learning transferable visual models from natural language
  supervision.
\newblock In \emph{International Conference on Machine Learning (ICML)}, pages
  8748--8763, 2021.

\bibitem[Rombach et~al.(2022)Rombach, Blattmann, Lorenz, Esser, and
  Ommer]{rombach2022ldm}
Robin Rombach, Andreas Blattmann, Dominik Lorenz, Patrick Esser, and Bj{\"o}rn
  Ommer.
\newblock High-resolution image synthesis with latent diffusion models.
\newblock In \emph{IEEE/CVF Conference on Computer Vision and Pattern
  Recognition (CVPR)}, pages 10684--10695, 2022.

\bibitem[Ruiz et~al.(2023)Ruiz, Li, Jampani, Pritch, Rubinstein, and
  Aberman]{ruiz2023dreambooth}
Nataniel Ruiz, Yuanzhen Li, Varun Jampani, Yael Pritch, Michael Rubinstein, and
  Kfir Aberman.
\newblock {DreamBooth}: Fine tuning text-to-image diffusion models for
  subject-driven generation.
\newblock In \emph{IEEE/CVF Conference on Computer Vision and Pattern
  Recognition (CVPR)}, pages 22500--22510, 2023.

\bibitem[Salimans and Ho(2022)]{salimans2022progressive}
Tim Salimans and Jonathan Ho.
\newblock Progressive distillation for fast sampling of diffusion models.
\newblock In \emph{International Conference on Learning Representations
  (ICLR)}, 2022.

\bibitem[Song et~al.(2021)Song, Meng, and Ermon]{song2021ddim}
Jiaming Song, Chenlin Meng, and Stefano Ermon.
\newblock Denoising diffusion implicit models.
\newblock In \emph{International Conference on Learning Representations
  (ICLR)}, 2021.

\bibitem[{Stability AI}(2022)]{stabilityai2022sd2}
{Stability AI}.
\newblock {Stable Diffusion 2}.
\newblock \url{https://huggingface.co/stabilityai/stable-diffusion-2}, 2022.

\bibitem[von Platen et~al.(2022)von Platen, Patil, Lozhkov, Cuenca, Lambert,
  Rasul, Davaadorj, and Wolf]{vonplaten2022diffusers}
Patrick von Platen, Suraj Patil, Anton Lozhkov, Pedro Cuenca, Nathan Lambert,
  Kashif Rasul, Mishig Davaadorj, and Thomas Wolf.
\newblock Diffusers: State-of-the-art diffusion models.
\newblock \url{https://github.com/huggingface/diffusers}, 2022.

\bibitem[Wang et~al.(2021)Wang, Xie, Dong, and Shan]{wang2021realesrgan}
Xintao Wang, Liangbin Xie, Chao Dong, and Ying Shan.
\newblock {Real-ESRGAN}: Training real-world blind super-resolution with pure
  synthetic data.
\newblock In \emph{IEEE/CVF International Conference on Computer Vision
  Workshops (ICCVW)}, pages 1905--1914, 2021.

\bibitem[Wang et~al.(2004)Wang, Bovik, Sheikh, and Simoncelli]{wang2004ssim}
Zhou Wang, Alan~C. Bovik, Hamid~R. Sheikh, and Eero~P. Simoncelli.
\newblock Image quality assessment: From error visibility to structural
  similarity.
\newblock \emph{IEEE Transactions on Image Processing}, 13\penalty0
  (4):\penalty0 600--612, 2004.

\bibitem[Xie et~al.(2023)Xie, Yao, Shi, Liu, Zhou, Liu, Li, and
  Li]{xie2023difffit}
Enze Xie, Lewei Yao, Han Shi, Zhili Liu, Daquan Zhou, Zhaoqiang Liu, Jiawei Li,
  and Zhenguo Li.
\newblock {DiffFit}: Unlocking transferability of large diffusion models via
  simple parameter-efficient fine-tuning.
\newblock In \emph{IEEE/CVF International Conference on Computer Vision
  (ICCV)}, pages 4230--4239, 2023.

\bibitem[Zhang et~al.(2023)Zhang, Rao, and Agrawala]{zhang2023controlnet}
Lvmin Zhang, Anyi Rao, and Maneesh Agrawala.
\newblock Adding conditional control to text-to-image diffusion models.
\newblock In \emph{IEEE/CVF International Conference on Computer Vision
  (ICCV)}, pages 3836--3847, 2023.

\bibitem[Zhang et~al.(2018)Zhang, Isola, Efros, Shechtman, and
  Wang]{zhang2018lpips}
Richard Zhang, Phillip Isola, Alexei~A. Efros, Eli Shechtman, and Oliver Wang.
\newblock The unreasonable effectiveness of deep features as a perceptual
  metric.
\newblock In \emph{IEEE/CVF Conference on Computer Vision and Pattern
  Recognition (CVPR)}, pages 586--595, 2018.

\end{thebibliography}
}

\end{document}